# Placement Matters: Retention-Aware Frequency-Support Windows for Fourier-Domain Parameter-Efficient Fine-Tuning

Likhith Gopisetty — Salesforce (lgopisetty@salesforce.com)

**Abstract**

Parameter-efficient fine-tuning adapts a pretrained model to a new task while keeping its weights frozen, but the adapted model can still lose behavior it had on its pretraining distribution. Fourier-domain adapters such as FourierFT learn a small set of discrete Fourier transform (DFT) coefficients and reconstruct the weight update with an inverse 2-D DFT. They usually choose the learnable frequency locations uniformly at random over the whole frequency grid, or bias them using downstream accuracy alone. We ask a narrower question: at a fixed coefficient budget, does *where* the learnable coefficients are allowed to live affect how much pretrained behavior is degraded? We restrict the learnable coefficients to a frequency-support window, defined as a Cartesian product of circularly wrapped intervals around a configurable center frequency, and sample a fixed number of coordinates from it with a stored per-layer seed. On RoBERTa-base adapted to SST-2 (294,912 adapter parameters, five paired seeds), each of four windows centered away from zero frequency lowered the increase in pseudo-negative-log-likelihood on a fixed WikiText-2 probe by 12.4–14.7% relative to the zero-centered window. All five seeds favored the shifted window in every comparison (paired $t = 4.07$–$11.03$, $df = 4$; each comparison statistically significant). SST-2 accuracy stayed between 93.26% and 93.90%. The effect was a step-down followed by a plateau rather than a monotonic trend, and a RoBERTa-large run showed no statistically significant placement effect under the tested settings. We also describe a retention-aware procedure for selecting a placement, an optional load-time check that can reject adapters whose stored frequency coordinates do not match, and extensions that move the window during training.

## 1. Introduction

Large pretrained models are increasingly adapted to many downstream tasks, tenants or agent skills from a single shared copy of the base weights. Parameter-efficient fine-tuning (PEFT) makes this practical by training a small number of new parameters while the pretrained weights stay frozen [1, 2]. Freezing the stored weights does not, however, freeze the model’s *behavior*. Once the update is added, the adapted model can perform worse on its original pretraining distribution even as it learns the new task. This is a form of catastrophic forgetting [7, 8], and it also affects low-rank adapters [9]. When one base model serves many adapters, this degradation matters because each adapted model is expected to keep the general capabilities of the base.

Fourier-domain adapters are a particularly compact family of PEFT methods. FourierFT [3] treats the weight update $\Delta W$ of a $d_1 \times d_2$ matrix as the inverse 2-D DFT of a sparse spectrum. Only $n$ spectral coefficients are learned, and their locations are fixed before training. In existing Fourier-domain adapters, those locations are typically drawn uniformly at random over the full frequency grid, including the lowest frequencies. Alternatively, sampling can be biased toward a central frequency chosen by downstream task accuracy alone. Neither option considers how the *location* of the learnable coefficients affects how much pretrained knowledge is forgotten.

This paper studies location as a controlled variable. We keep the coefficient count, scaling, learning rate, schedule, seeds and evaluation probe fixed. We change only where the coefficients may be placed, by restricting them to a **frequency-support window** of configurable center and width. We then measure both task accuracy and degradation of pretrained-model behavior.

**Contributions.**

1. **A configurable frequency-support window for Fourier-domain adapters** (Section 3). The window is a Cartesian product of circularly wrapped 1-D intervals centered at a chosen center frequency. A fixed number of coordinates is sampled from it deterministically with a stored per-layer seed. Changing the center changes *where* the coefficients may live without adding trainable parameters.
2. **A controlled, budget-matched study of placement versus forgetting** (Sections 4–5). On RoBERTa-base/SST-2, all four windows centered away from zero frequency lowered measured degradation (mean ΔpNLL) by 12.4–14.7% relative to the zero-centered window. Task accuracy stayed in a comparable range. We report the negative and null results alongside: no established monotonic trend, no significant overall width trend, and no significant placement effect on RoBERTa-large under the tested settings.
3. **A retention-aware selection and deployment procedure** (Sections 3.5–3.7). Candidate placements are compared on task performance *and* a pretrained-domain retention measure. An adapter may be stored with its window parameters, seed and a coordinate record. At load time, an adapter whose reconstructed coordinates do not match the record may be rejected. We also describe, without evaluating, extensions that move or resize the window during training under feedback and budget constraints.

## 2. Background and related work

**Parameter-efficient fine-tuning.** Adapter layers [2] and low-rank adaptation (LoRA) [1] train a small number of parameters on top of a frozen model. LoRA parameterizes $\Delta W = BA$ with low rank. Biderman et al. [9] show that such adapters forget less than full fine-tuning but still forget.

**Fourier-domain adaptation.** FourierFT [3] learns $n$ real-valued coefficients at fixed spectral positions of each adapted matrix and reconstructs $\Delta W = \alpha \cdot \mathrm{Re}(\mathrm{IDFT2}(S))$, where $S$ is the sparse spectrum. The positions are chosen at random over the whole grid. FourierFT also reports an option that biases the positions toward a favored central frequency, which is evaluated by downstream accuracy. LoCA [4] uses an inverse discrete cosine transform and learns *which* frequency locations to use, with location selection driven by the task objective. A concurrent study applies sparse Fourier adapters to continual learning in LLMs and discusses forgetting [6]. Spectral-clipping LoRA [5] addresses forgetting through the singular-value spectrum of the update. That is a different notion of “spectrum”: SVD components, not DFT frequency coordinates.

**Our position.** We do not propose a new Fourier adapter. We take the FourierFT parameterization as given and study one design choice it leaves open: the placement of a fixed-size candidate region in the 2-D DFT grid. We use pretrained-domain retention, not only task accuracy, to judge that choice. Prior work either does not restrict placement, restricts it for task accuracy, or controls a different spectrum.

**Measuring retention in masked language models.** For a masked language model we measure pseudo-log-likelihood [14]. Each token of a probe text is masked in turn, and we record the log-probability the model assigns to the original token. Comparing the adapted and pretrained models on the *same* fixed probe gives a measure of how far the adapted model’s language behavior has moved.

# 3. Method

## 3.1 Fourier-domain weight update

Let $W_0 \in \mathbb{R}^{d_1 \times d_2}$ be a pretrained weight matrix, for example a query or value projection of a Transformer layer. The frequency grid for this matrix is determined by its dimensions: it has $d_1$ row-frequency indices and $d_2$ column-frequency indices, so an update reconstructed on the grid has the same shape as $W_0$. The grid is determined from the shape alone, and $W_0$ is neither transformed nor modified to obtain it. (Optionally, the DFT of $W_0$ can be computed for analysis or to inform the choice of window, but the trainable coefficients are kept separate from it.)

Let $\{(k_i, \theta_i)\}_{i=1}^{n}$ be a set of $n$ selected frequency coordinates $k_i = (r_i, s_i)$ with trainable coefficients $\theta_i$. The sparse frequency-domain representation $S$ holds $\theta_i$ at $k_i$ and zero elsewhere. The weight update and adapted weights are

$$\Delta W = \alpha \cdot \mathrm{Re}\left(\mathrm{IDFT2}(S)\right), \qquad W = W_0 + \Delta W, \qquad (1)$$

where $\alpha$ is an adaptation scaling factor. Only the $\theta_i$ are trained. $W_0$ stays frozen and stored unchanged, and the update is added along a separate path (Fig. 1).

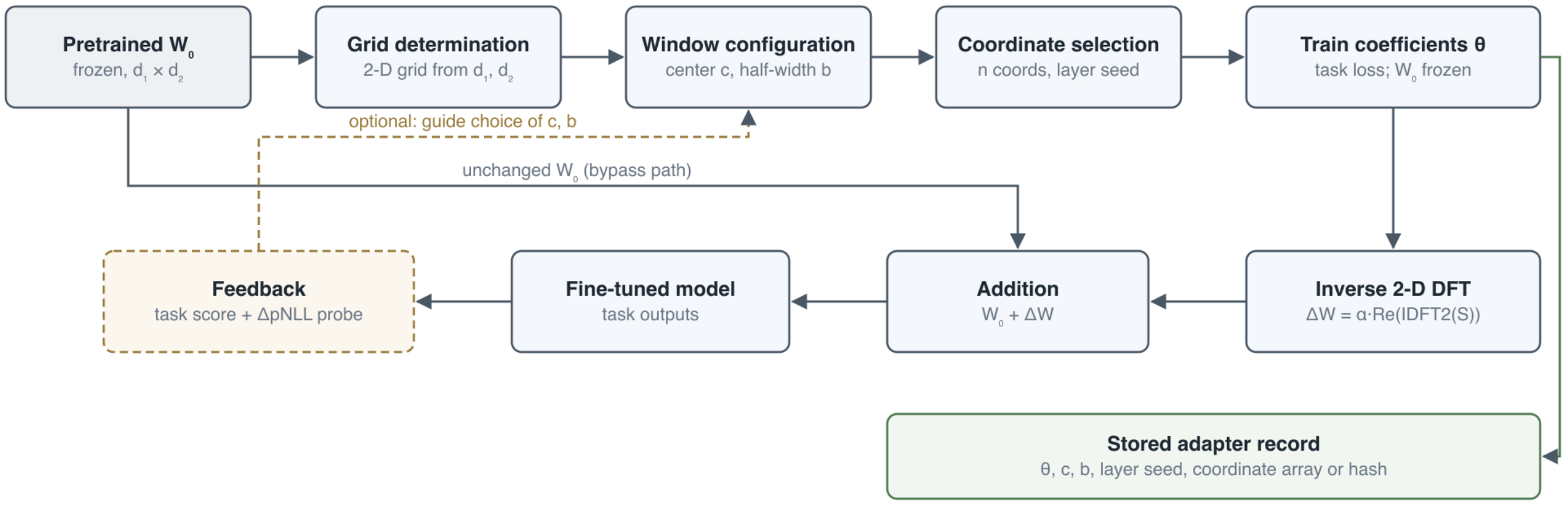

**Figure 1.** Fine-tuning framework. The pretrained matrix $W_0$ only supplies its dimensions to grid determination and is otherwise passed unchanged to the addition step. A frequency-support window, set by a center c and half-width b, limits where a fixed number of coefficients may be placed. The trained coefficients are turned into $\Delta W$ by an inverse 2-D DFT and added to $W_0$. Feedback from task performance and a retention probe can guide the choice of c and b. An adapter may be stored with its window parameters, seed and a coordinate record.

## 3.2 Frequency-support window

A window is set by a center frequency $c = (c_r, c_c)$ and a half-width parameter $b$. On an axis of length d, let $I_d(c, b)$ denote an interval of 2b consecutive indices centered at c, with indices mapped modulo d so that the interval wraps circularly (2). For the settings used here, b is a half-width: $b = 192$ gives 384 eligible indices per axis. The two-dimensional window is the Cartesian product

$$\Omega(c, b) = I_{d_1}(c_r, b) \times I_{d_2}(c_c, b). \qquad (3)$$

Indices that run past either end of an axis wrap to the other end. A window centered at zero frequency therefore covers both the lowest indices and the highest indices of the axis (Fig. 2a, $c = 0$). For a 768-index axis, index 0 is zero frequency and index 384 is the Nyquist frequency. With $b = 192$, each interval has 384 indices, and a $768 \times 768$ grid gives a $384 \times 384$ window with 147,456 eligible coordinate pairs (Fig. 2b).

Window placement is defined by frequency location and width, not by ranking the magnitudes of any coefficients. Two consequences of Eq. (3) are worth stating:

- **Moving the center is not the same as excluding low frequencies.** With $b = 192$, the window centered at $c = 192$ still contains the zero-frequency coordinate. Shifting the center changes the candidate region, but it does not guarantee that every low-frequency coordinate is removed.
- **The center coordinate itself need not be trained.** The center fixes where the window sits; it is not automatically one of the selected coordinates.

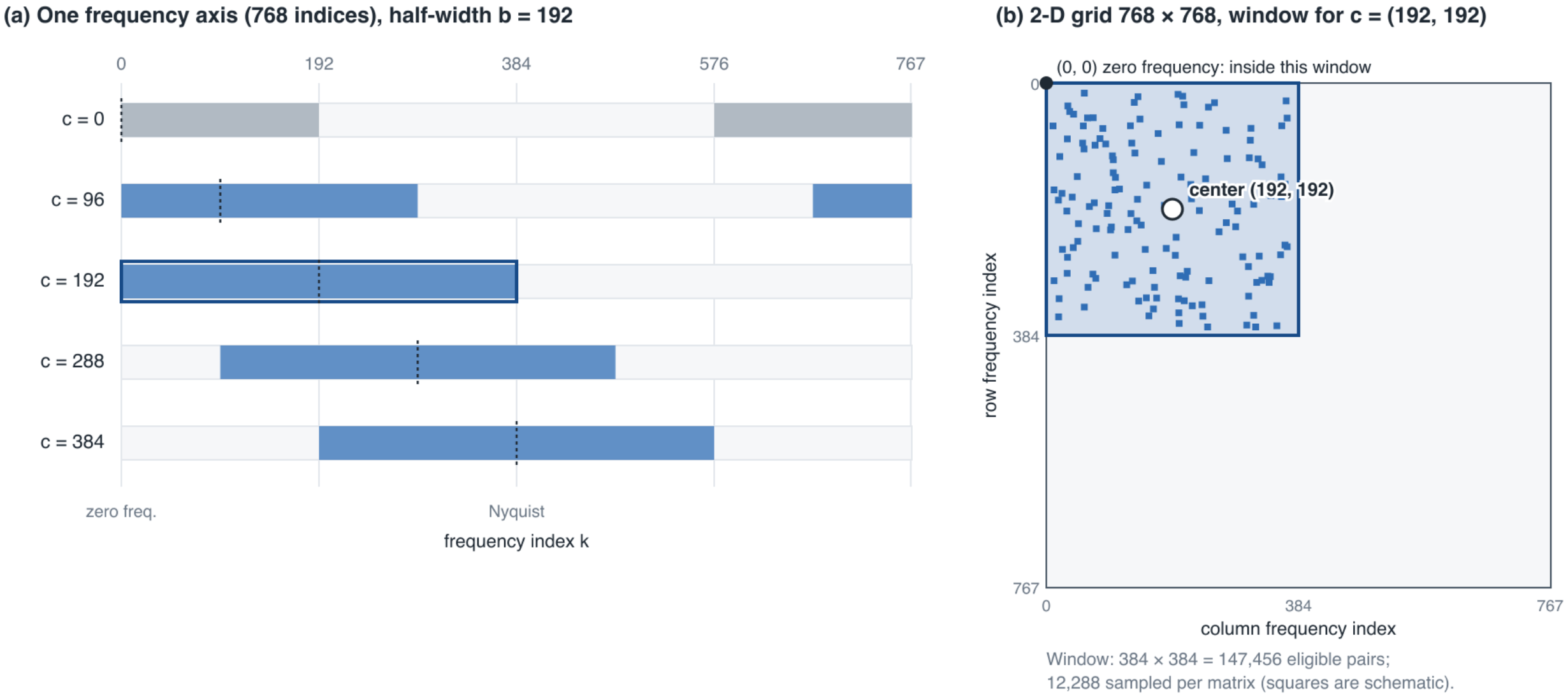

**Figure 2.** Frequency-support windows. (a) Five placements along one 768-index axis with half-width $b = 192$: centers $c = 0$, 96, 192, 288 and 384 (Nyquist). Windows wrap circularly; the $c = 0$ and $c = 96$ windows reach the top end of the axis. The $c = 192$ window, outlined, still contains index 0. (b) The 2-D window for $c = (192, 192)$: a $384 \times 384$ region of the $768 \times 768$ grid, which includes the zero-frequency coordinate $(0, 0)$. Squares illustrate sampled coordinates; the drawing is schematic.

### 3.3 Deterministic coordinate selection

From $\Omega(c, b)$, a fixed number $n$ of coordinates is sampled using a seed stored for the layer. The same (c, b, seed) reproduces the same coordinates, so the coordinate mapping used in training can be rebuilt when the adapter is loaded. The window may contain many more eligible coordinates than are selected; in our setting, 12,288 of 147,456. Changing the width therefore changes the candidate region, not the number of trainable parameters. A window must contain at least $n$ eligible coordinates, and a configuration that fails this check can be excluded.

Because $n$ is fixed, **changing c changes where the coefficients may be placed but adds no trainable parameters.** The inverse-DFT reconstruction and the addition step are the same for every placement. Comparing several candidate placements does, however, cost extra training and evaluation compute.

### 3.4 Training

During training, the task loss is computed from the model’s outputs with the current weights $W_0 + \Delta W$. Its gradient is taken with respect to the selected coefficients $\theta_i$ only, and the coordinates stay fixed for a given window. Coefficients at unselected coordinates remain untrained. For classification, a task-specific head may also be trained. Both the adapter and head parameter counts are held fixed when placements are compared.

### 3.5 Measuring retention

We measure degradation of pretrained-model behavior as

$$\Delta\text{pNLL} = \text{pNLL}(\text{fine-tuned model}) - \text{pNLL}(\text{pretrained model}), \tag{4}$$

with both terms computed on the *same* fixed probe corpus. For a masked language model, pNLL is the negative masked-language-model pseudo-log-likelihood [14]. Each token position in a probe block is masked in turn, the log-probability of the original token is recorded, and the sum is negated. The result is normalized by the number of scored tokens and averaged over the probe blocks. A larger positive $\Delta\text{pNLL}$ means more measured degradation relative to the pretrained model on that probe. For autoregressive models, the same role can be filled by the difference in token negative log-likelihood or perplexity, or by a KL divergence between the two models’ output distributions on the probe.

$\Delta\text{pNLL}$ is a **proxy**. It measures how far the adapted model’s language-modeling behavior has moved on a particular corpus. It is not a direct measure of retained facts or safety behavior.

### 3.6 Retention-aware placement selection

Placement is set by configuration parameters $(c, b)$. These can be supplied by a user or determined automatically, for example from stored defaults or from a comparison of candidates. Algorithm 1 gives the candidate comparison used in this paper.

**Algorithm 1 — Retention-aware placement selection (separate candidate runs)**

**Input:** pretrained model; candidate centers $C$; half-width $b$; coefficient count $n$; fixed training settings (scaling, learning rate, schedule, paired seeds); fixed retention probe $P$; task threshold $\tau$.

1. For each $c \in C$, and from the same pretrained model:
   a. build $\Omega(c, b)$ for every adapted matrix and sample $n$ coordinates with the stored per-layer seed;
   b. train the coefficients with $W_0$ frozen, using the fixed training settings;
   c. record the task score and $\Delta\text{pNLL}$ on $P$.
2. Keep the candidates whose task score is at least $\tau$.
3. Among them, select a candidate with a lower $\Delta\text{pNLL}$ than another candidate.
4. Reconstruct $\Delta W$ from the selected adapter (Eq. 1) and operate the model with $W_0 + \Delta W$.

The candidates are trained in separate runs; the window is not moved during a single run. The feedback from step 1c can also be shown to a user who then chooses $c$ and $b$.

### 3.7 Persistence and load-time verification

An adapter may be stored with its coefficients $\theta$, center $c$, half-width $b$ and the layer seed. In some embodiments it also carries a **coordinate record**. The record is either the ordered array of selected coordinates or a cryptographic hash of that array. The record matters because rebuilding the coordinate array and checking only its dimensions may not detect a wrong center, width or seed: the array would have the right shape but point to the wrong frequencies.

**Algorithm 2 — Load-time verification**

1. Rebuild the coordinate mapping from the stored ($c$, $b$, seed) and check that the rebuilt array has the expected dimensions for the layer.
2. Compare the rebuilt array with the stored record, element by element or by hashing the rebuilt array.
3. Check that every rebuilt coordinate falls in $\Omega(c, b)$, with row and column indices inside their wrapped intervals.
4. If any check fails, the adapter may be rejected and an error reported, so no $\Delta W$ is produced from coefficients at the wrong locations. Otherwise reconstruct $\Delta W$ (Eq. 1).

Because the stored $W_0$ is never modified, one copy of the base weights can serve many adapters. Each adapter is tied to a task, tenant or user and carries its own window parameters and seed. In an agent system, an orchestrator can select the adapter for a session or subtask type and load it. Different agent instances then share the same $W_0$. Example subtasks include tool-use request generation, code repair and issue summarization.

## 4. Experimental setup

**Model and task.** RoBERTa-base [10] adapted to the SST-2 sentiment classification task [11, 12]. We adapt the $768 \times 768$ query and value projection matrices, 24 matrices in total.

**Adapter budget.** Half-width $b = 192$ gives a $384 \times 384$ window per matrix (147,456 eligible coordinates), from which $n = 12{,}288$ coordinates are selected. That is 2.1% of each $768 \times 768$ grid and 8.3% of the window. Across 24 matrices this gives **294,912 adapter parameters**. With the 592,130-parameter classification head, the model has **887,042 trainable parameters**. These counts are the same for every placement.

**Placements.** The center is varied over $c \in \{0, 96, 192, 288, 384\}$. The value sets both the row and column components of the center, for example (192, 192). Everything else is identical across conditions: the coefficient count, adaptation scaling, learning rate, training schedule (a common endpoint of 21,050 steps) and retention probe.

**Seeds.** We run five paired training seeds per placement. Seed $s$ in one condition is compared with seed $s$ in the zero-centered condition.

**Retention probe.** A fixed set of 128 WikiText-2 [13] text blocks, scored with masked-LM pseudo-log-likelihood (Section 3.5). The same blocks are used for the pretrained model and every adapted model.

**Statistics.** For each shifted center, we report a paired t-statistic ($df = 4$) on the per-seed $\Delta\text{pNLL}$ against the zero-centered condition, and report the relative reduction of the mean, $(\Delta\text{pNLL}_0 - \Delta\text{pNLL}_c)/\Delta\text{pNLL}_0$.

# 5. Results

## 5.1 Placement at a fixed budget (main result)

**Table 1.** RoBERTa-base on SST-2, $b = 192$, 294,912 adapter parameters in every row. Values are means over five paired seeds. Lower ΔpNLL means less measured degradation on the WikiText-2 probe.

| Center c | Condition | Mean ΔpNLL ↓ | SST-2 accuracy | Reduction vs. c = 0 |
| ---: | :--- | ---: | ---: | ---: |
| 0 | zero-centered | 3.9285 | 93.72% | — |
| 96 | shifted | 3.3933 | 93.83% | 13.6% |
| **192** | shifted | **3.3506** | **93.90%** | **14.7%** |
| 288 | shifted | 3.4431 | 93.26% | 12.4% |
| 384 | Nyquist-centered | 3.4371 | 93.74% | 12.5% |

**Table 2.** Paired comparison of each shifted center against $c = 0$ (five paired seeds, df = 4). Each comparison was statistically significant.

| Center c | Paired t | Seeds favoring shifted center |
| ---: | ---: | ---: |
| 96 | 4.14 | 5 / 5 |
| 192 | 11.03 | 5 / 5 |
| 288 | 4.07 | 5 / 5 |
| 384 | 4.94 | 5 / 5 |

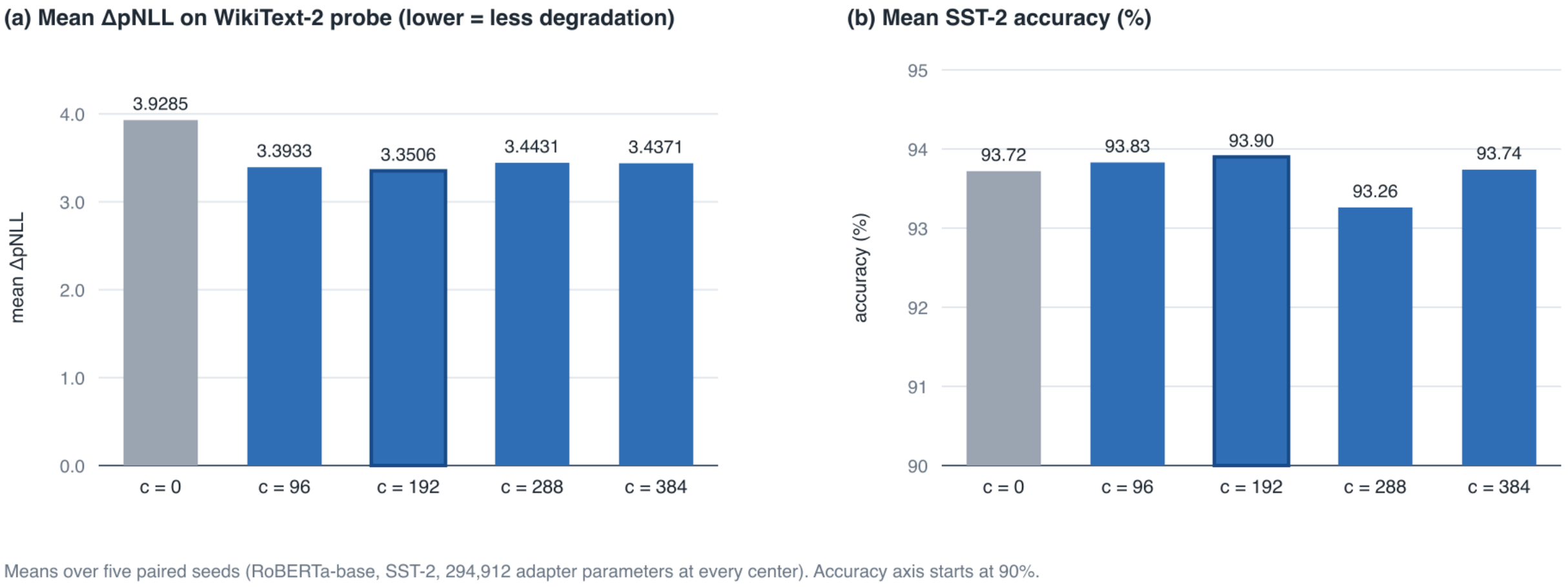

**Figure 3.** Main result (values from Table 1). (a) Mean ΔpNLL on the WikiText-2 probe; the zero-centered window is in gray. (b) Mean SST-2 accuracy; this axis starts at 90%. Every condition has the same trainable-parameter count.

There are three findings.

**(i) Moving the window away from zero frequency lowered measured degradation at the same budget.** All four shifted windows had a lower mean ΔpNLL than the zero-centered window, by 12.4–14.7%. All five paired seeds favored the shifted window in every comparison, and each paired comparison was statistically significant (Table 2).

**(ii) Task accuracy stayed comparable.** Mean SST-2 accuracy ranged from 93.26% to 93.90% across the five placements. The center-192 window had both the lowest mean ΔpNLL and the highest mean accuracy of the tested configurations.

**(iii) The pattern is a step-down followed by a plateau, not a monotonic trend.** A monotonic improvement with increasing center frequency was not established. ΔpNLL dropped once the window left zero frequency and then stayed roughly level, and the four shifted windows could not be statistically distinguished from one another. **Center 192 is therefore the best of the tested settings, not a universally optimal choice**, and its 14.7% is the best of four tested shifted centers. The more robust statement is that *every* tested shifted placement improved on the zero-centered one.

### 5.2 Window width

In a separate controlled comparison, we varied the width parameter over $b \in \{64, 96, 128, 192\}$, including low- versus high-placement comparisons. The overall width trend was **not statistically significant**. The strongest individual low-versus-high comparison was at $b = 192$, the configuration used in Table 1. We therefore do not claim a dose-response relationship with width. Width, like center, should be chosen by measuring task performance and retention for the model and setup at hand.

### 5.3 A larger model: RoBERTa-large (null result)

We repeated a placement comparison on RoBERTa-large with $b = 256$ and adaptation scaling 140, using a retention probe matched to that model. It showed **no statistically significant placement effect** under the tested conditions. Two influences need further study: the adaptation scaling inherited from earlier settings, and the small number of seeds. This run does not establish a uniform retention benefit across model sizes. In practice, each new model should be evaluated separately, including its scaling, before a placement is chosen.

## 6. Discussion

**What the evidence supports.** In one controlled setting, the location of a fixed-size Fourier support region changed how much the adapted model’s behavior moved on a pretraining-domain probe, while task accuracy stayed comparable and the parameter count stayed fixed. In that setting, placement acts as a retention knob that costs no extra trainable parameters. It is cheap to expose as a configuration parameter and to include in model selection alongside task accuracy.

**What it does not support.** We have not established *why* placement matters. A shifted center does not necessarily exclude all low-frequency coordinates; the $c = 192$ window still contains zero frequency. We have not shown a monotonic relationship with center or width. We have not shown that the effect transfers to other models, tasks or retention probes; the RoBERTa-large run showed no statistically significant placement effect.

**Cost.** For a single chosen configuration, a shifted window costs the same as a zero-centered one: the same $n$ parameters, the same inverse DFT and the same addition. Searching over candidate placements does add training and evaluation compute.

**Why store a coordinate record?** If coordinates are re-derived from a seed and window parameters at load time, a configuration error such as a wrong center or width produces an array of the correct shape at the wrong frequencies. The adapter would then load without error but apply its coefficients at the wrong locations. Storing a coordinate array or hash and checking membership in the window turns this silent failure into an explicit rejection.

### 6.1 Extensions (described, not evaluated)

The framework also supports moving or resizing the window *during* a single training run. **None of the following is evaluated in this paper.**

- **Scheduled movement.** The center is changed after a stored number of iterations, or at stage boundaries, and $n$ coordinates are re-sampled in the moved window.
- **Coefficient carry-over.** When a move changes the coordinate set, coefficients at coordinates present in both sets keep their values. New coordinates start at zero with reset optimizer state. Dropped coordinates are removed, so the number of active coefficients stays fixed instead of accumulating. The previous state is checkpointed, so a move that does not help can be undone.
- **Feedback-driven control.** At evaluation intervals, task performance (validation accuracy or loss) and the retention measure are compared against a performance threshold and a maximum allowed degradation. A plateau or excess degradation triggers short trials of other centers or widths, each started from a checkpoint. A trial that meets the threshold with lower degradation is kept; otherwise the checkpoint is restored.
- **Adaptive intervals and budgets.** The interval between moves can be shortened or lengthened within stored limits. The decision can use task progress, degradation, training efficiency (improvement per unit of time), a trainable-parameter budget or a compute budget. In these embodiments the number of trainable coefficients is held fixed when an adjustment is made.

## 7. Limitations

- **Narrow evidence base.** The positive result comes from one model (RoBERTa-base), one task (SST-2), one retention probe (WikiText-2) and five seeds per condition.
- **Proxy metric.** ΔpNLL measures movement of masked-LM behavior on one corpus, not retained knowledge or safety.
- **Baseline scope.** The reference condition is the zero-centered window at the same budget. Uniform full-grid FourierFT, LoRA and other retention-oriented methods were not compared in this study.
- **Best of four.** The 14.7% figure belongs to the best of four tested shifted centers. The four shifted centers are statistically indistinguishable.
- **Larger model.** The RoBERTa-large run showed no significant effect under the tested scaling and seed count.
- **Unevaluated extensions.** The dynamic window-movement procedures in Section 6.1 are described but not tested.

## 8. Conclusion

At a fixed coefficient budget, *where* a Fourier-domain adapter may place its learnable coefficients can affect how much of the pretrained model’s behavior is preserved, while task accuracy remains comparable. On RoBERTa-base/SST-2, every tested window centered away from zero frequency lowered measured degradation by 12–15%, with comparable accuracy and no extra parameters. Because the effect plateaued and was not statistically significant on RoBERTa-large under the tested settings, we recommend treating placement as a configuration parameter. It should be chosen per model by measuring task performance and retention together, rather than fixed to a particular value.